%% file: main.tex
\pdfoutput=1
\documentclass{article}
\usepackage[dblblindworkshop, final]{neurips_2026}
\workshoptitle{Towards Test-Time Continual Learning Agents}
\makeatletter
\renewcommand{\@noticestring}{Accepted at the NeurIPS \@neuripsyear\ Workshop: \@workshoptitle.}
\makeatother
\usepackage[utf8]{inputenc}
\usepackage[T1]{fontenc}
\usepackage{amsmath,amssymb,booktabs,graphicx,microtype}
\usepackage{tikz}
\usetikzlibrary{arrows.meta,positioning,fit,backgrounds}
\usepackage{hyperref}
\usepackage{url}
\hypersetup{colorlinks=true,citecolor=blue,linkcolor=blue,urlcolor=blue}

\title{What Adapter Reuse Buys: Early Gains and the Cost of Source Selection}

\author{%
  Mohaddeseh Tabrizian$^{1}$\thanks{Corresponding author: \texttt{mohaddeseh.tabrizian@dfki.de}}, \;
  Islam Mesabah$^{1}$, \;
  Sebastian Josef Vollmer$^{1}$ \\[2pt]
  $^{1}$German Research Center for Artificial Intelligence (DFKI), Kaiserslautern, Germany \\
}
\begin{document}
\maketitle

\begin{abstract}
We isolate one decision in continual task acquisition: whether to train a new adapter from the identity initialization or initialize it from a copy of a previously trained adapter. We study this decision for Orthogonal Fine-Tuning (OFT) using a frozen backbone, a library of 23 source adapters, and 12 Super-Natural Instructions tasks spanning question answering, classification, generation, and editing. All tasks are cast as text-to-text prediction, and we score each generated output against its reference using lowercased whitespace-token F1, the harmonic mean of token precision and recall. We compare identity initialization, which we call cold training, with six reuse policies over three paired seeds and eight validation checkpoints. Every reuse policy improves mean validation-curve token F1 by 3.97--5.96 points, with target-bootstrap intervals above zero. The benefit is sharp but short-lived: 58--88\% of the summed gain appears at step 25, and no policy improves mean final-test quality. Random reuse captures 68\% of the best policy's mean curve gain, while a learned five-feature selector has no resolved advantage over simpler rules and fully charged profiling leaves no common wall-time coverage. Thus, OFT reuse provides an early optimization head start in this acquisition setting, but the value of paying to select a particular source remains unestablished.
\end{abstract}

\section{Introduction}

Parameter-efficient fine-tuning allows a continual agent to store a small task-specific adapter for each acquired task while sharing one frozen backbone \citep{hu2022,qiu2025}. The resulting \emph{adapter library} contains the adapters learned on earlier tasks. When labeled data for a new task arrive, the agent must initialize a new trainable adapter. It can start from the identity initialization, which we call \emph{cold training}, or copy an adapter from the library and continue training that copy on the new task, which we call \emph{reuse}. The copied adapter is only an initialization for learning; it is not used to answer the new task directly.

We isolate this acquisition-stage choice. We do not study which adapter should be used at inference, whether previously learned tasks are retained, or how a complete continual agent behaves over a sequence of tasks. Instead, we ask two focused questions. First, does starting from a previously trained adapter improve learning relative to cold training? Second, if reuse helps, is profiling the new task to select a particular source worth its additional cost?

Prior work shows that adapters, soft prompts, and task representations can support transfer and source selection \citep{poth2021,vu2022,zhou2022,kim2023}. However, endpoint-only comparisons do not show whether reuse produces a better final model or merely advances the first part of the learning curve. Mean transfer can also hide substantial harm on individual targets, while source profiling can cost more than the improvement it provides \citep{poth2021}. Evaluating acquisition therefore requires learning trajectories, final quality, target-level harm, and selection cost to be reported separately.

Our setting contains a frozen base model and an immutable library of 23 Orthogonal Fine-Tuning (OFT) adapters \citep{qiu2023}. We test 12 heterogeneous text-to-text target tasks, including question answering, classification, generation, and editing. For every task, the model generates an output string, which we compare with the reference using the token-F1 metric defined in Section~\ref{sec:setup}. We compare random reuse, four single-signal selection rules, and a learned predictor combining gradient direction, generator proximity, realized adapter action, source loss, and task-embedding similarity. Each reuse run is paired with cold training at eight checkpoints over three seeds.

Our central finding is a separation between the value of \emph{reuse} and the value of \emph{selection}. Every reuse policy improves the mean validation trajectory by roughly four to six F1 points, but most of that gain appears at the first checkpoint and disappears later. No policy improves mean final-test quality. Random reuse already captures 68\% of the largest mean gain. More elaborate selection does not produce a resolved mean advantage, nearest-generator reuse collapses to the same source for every target, and fully charged scored policies cost four to five times as much as random reuse. Thus the library supplies a useful short-horizon optimization prior, while the case for paying to identify a particular source remains unestablished. Our contributions are:
\begin{itemize}
  \item evidence across 12 targets, three paired seeds, and eight checkpoints that every tested OFT reuse policy improves mean early learning progress but not mean final-test quality;
  \item a cost-aware comparison showing that a learned selector has no resolved mean advantage over cheap reuse, together with an audit that exposes a seemingly target-conditioned geometry rule as a constant-source baseline;
  \item an evaluation template that separates trajectory utility, endpoint quality, target-level harm, and profiling cost---the quantities a continual agent must trade off when reusing prior skills.
\end{itemize}

\paragraph{Relation to test-time continual learning.}
Test-time training and continual test-time adaptation update models after deployment under distribution shift \citep{sun2020,wang2022cotta}. We study a complementary supervised acquisition step for agents that receive labeled feedback after deployment. In a future sequential agent, each acquired task could add an adapter to a persistent library. Our experiments isolate only the next acquisition decision---cold training or reuse---and measure its effects on learning progress, compute, and harmful transfer. Inference-time routing, retention, and full sequential behavior remain outside our scope.

\section{Related Work}

\paragraph{Reusable modules and source selection.}
LoRA learns low-rank weight updates, while OFT parameterizes orthogonal transformations \citep{hu2022,qiu2023}; scalable input-centric OFT makes the latter usable beyond its original diffusion setting \citep{qiu2025}. We use OFT for its common parameter space, not as a claim of superiority over LoRA. A direct predecessor compares intermediate-task selection for frozen-backbone adapters across 42 source and 11 target tasks and finds positive mean transfer alongside harmful source--target pairs \citep{poth2021}. We instead study OFT warm-start trajectories, final quality, harm severity, and selection cost.

SPoT transfers learned soft prompts to initialize target adaptation \citep{vu2022}, efficiently tuned parameters have been used as task embeddings \citep{zhou2022}, and TaskWeb uses measured pairwise transfer to select sources \citep{kim2023}. These provide precedents for PEFT warm starts and transfer prediction under settings different from ours.

\paragraph{Adapter libraries and continual allocation.}
Prior work builds LoRA libraries through model-based clustering and introduces Arrow for zero-shot routing \citep{ostapenko2024}, whereas we predict the value of an initializer for subsequent training. CABLE allocates examples to existing or new adapters using gradient similarity and reinforcement learning \citep{julian2025}; our library is fixed and selected sources are copied rather than updated. Limited gains from recycling public LoRAs through adaptive merging further motivate comparison with fresh adaptation \citep{liu2026}.

\paragraph{Negative transfer and abstention.}
Negative transfer is defined through degradation against a target-only reference \citep{wang2019negative}. Warm-started neural networks can also exhibit different optimization and generalization behavior in growing-data settings \citep{ash2020}; that finding does not identify the mechanism behind our results. Selective classification studies rejection with an explicit risk--coverage trade-off \citep{geifman2017}. Conformal risk control offers guarantees under specified assumptions \citep{angelopoulos2024}, but our fitted predictive scale is not calibrated by such a procedure. We report its observed behavior without interpreting it as a confidence bound or a safety guarantee.

\section{Adapter-Reuse Policies}
\label{sec:method}

\subsection{Problem statement}
Let $f_\theta$ be a frozen backbone and $\mathcal A=\{A_1,\ldots,A_S\}$ an immutable library of task-trained OFT adapters expressed in the same parameterization. For a new target $t$, a selection policy may inspect its labeled profiling split and the source library, but not its validation or test outcomes. Before target training begins, the policy chooses either the identity initialization $A_0$ (\emph{cold training}) or one source $A_s\in\mathcal A$ to copy into a new trainable target adapter (\emph{reuse}). The backbone and source library remain frozen, and either initialization is subsequently trained on the target with the same optimizer, data budget, and fresh optimizer state.

We ask whether reuse (i) improves learning progress under a fixed update budget, (ii) preserves any improvement on the final held-out test set, and (iii) avoids target-level harm at a selection cost that justifies using a more complex policy. The problem is therefore not inference-time routing: the selected source initializes supervised target learning rather than directly answering target requests.

\subsection{Outcome and negative transfer}

Our main outcome compares a warm start with the paired cold run for the same target, seed, and checkpoint. If $F_{t,a,r}(b)$ is validation token-F1 for target $t$, initialization $a$, seed $r$, and checkpoint $b$, then
\begin{equation}
 U_{t,a}=\frac{1}{3|\mathcal B|}\sum_{r=0}^{2}\sum_{b\in\mathcal B}
 \left[F_{t,a,r}(b)-F_{t,0,r}(b)\right].
 \label{eq:utility}
\end{equation}
Here $\mathcal B=\{25,50,\ldots,200\}$. Thus $U$ is simply the average warm-minus-cold difference across three seeds and eight checkpoints. Because token F1 is recorded on $[0,1]$, we report $100U$ as F1 points. The outcome measures progress under the same update budget, not time to a threshold or final quality.

We average $U$ equally across targets. A target counts as harmed when its unrounded $U$ is negative, so we report both the number and size of losses. We report final-test differences separately because a positive learning-curve average does not imply better final performance.

\subsection{OFT geometry and target-conditioned features}
\label{sec:geometry}

OFT represents adaptation with block-diagonal orthogonal transformations \citep{qiu2023,qiu2025}. A shared block layout and parameterization make our adapters' generator coordinates comparable, allowing any source to initialize any target. We construct the transformations with OFT's Cayley parameterization; the accompanying code provides reconstruction details.

From labeled profiling examples, we compute five signals for each source--target pair:
\begin{enumerate}
 \item \textbf{Direction:} alignment of the source adapter with the target's initial gradient.
 \item \textbf{Geometry:} coordinate distance between the source and a one-step target probe, not intrinsic distance between rotations.
 \item \textbf{Realized action:} normalized magnitude of the source-induced change in frozen-layer outputs on target examples.
 \item \textbf{Source loss:} the target loss when the source adapter is mounted.
 \item \textbf{Task embedding:} similarity between frozen-model representations of source and target examples.
\end{enumerate}
All signals use labeled profiling data, with reference outputs included in the embeddings; the gradient and one-step probes are computed separately. Nearest-generator reuse uses only geometry, whereas the learned selector combines all five signals.

\subsection{Directed transfer prediction}
Development contains every directed pair among 23 tasks. A ridge regression learns to predict warm-start utility from the five standardized signals. For standardized features $z$, let $x=(1,z^\top)^\top$, let $\hat U(x)=x^\top\hat w$ be the ridge prediction, and let $C$ be the fitted ridge covariance factor. We compute the predictive scale $s(x)=\hat\sigma\sqrt{1+x^\top Cx}$, where $\hat\sigma$ is the residual root-mean-square error, and rank sources by the learned score $\hat U(x)-0.5s(x)$. We choose the highest-scoring source and use cold training only if every score is non-positive. The penalty is heuristic, not a calibrated confidence bound. Target-category cross-fitting excludes edges whose target has the held-out category, although those tasks may still appear as sources. The final predictor is fitted on all development edges and frozen before the protocol-robustness evaluation.

\section{Experimental Protocol}
\label{sec:setup}

\paragraph{Model, library, and targets.}
We use \texttt{Qwen/Qwen3-1.7B} \citep{qwen2025} with OFT on \texttt{q\_proj} modules, non-shared blocks of size 16, the non-Neumann Cayley branch, and constrained OFT disabled. Development comprises 23 cold plus $23\times22$ directed warm cells (529 total), where a \emph{cell} is one target--initialization configuration. The reported protocol-robustness evaluation uses 12 Super-Natural Instructions (SNI) tasks \citep{wang2022} and runs only the unique initializations selected by the policies. These selections yield 65 cells, each run with three seeds and eight checkpoints, for 195 trajectories and 1,560 checkpoint records. The source library, predictor, tasks, splits, and seeds are fixed from the earlier protocol; Appendix~\ref{app:additional} describes that protocol and why the evaluation was repeated.

The evaluation task identities match a set of 12 SNI targets used in prior work \citep{ostapenko2024}; they span classification, question answering, generation, and editing (Appendix~\ref{app:tasks}). This reuses \emph{task identities}, not the Arrow/MBC benchmark protocol. That work uses different backbones, a FLAN-derived LoRA library, and ROUGE-L. We do not compare its published scores numerically with our token-F1 results.

\paragraph{Splits and evaluation.}
Within each task, identical input strings are grouped before approximately 60/20/10/10 training/profiling/validation/test splits. Evaluation-cohort totals are 40,064 training, 13,356 profiling, 6,677 validation, and 6,679 test examples. The profiling split is reserved in full to keep the policy's information set disjoint from training and evaluation, although selection consumes at most the first 64 profiling examples and embeddings the first 32 formatted examples. Prompts contain only the task input followed by an output marker, without SNI definitions or demonstrations. For example, a JFLEG grammatical-error-correction instance is presented as:
\begin{quote}
\small\raggedright
\texttt{Input: Then , define your goals and work hard to achieve them .}\\
\texttt{Output:}
\end{quote}
\noindent Its retained reference is ``Then define your goals and work hard to achieve them .'', which is not included in the generation prompt. We retain the first acceptable reference, lowercase and split both strings on whitespace, and count matched tokens with multiplicity. Token precision is the matched count divided by the number of generated tokens, token recall is the matched count divided by the number of reference tokens, and token F1 is their harmonic mean. This is not the official SNI scoring protocol; we use a graded token-overlap metric because exact match is near zero for every policy at the earliest checkpoints and cannot resolve trajectory differences there. The reported evaluation caps every training, profiling, embedding, and evaluation sequence at 512 tokens and uses greedy decoding with a fixed limit of 128 new tokens, independent of reference length.

\paragraph{Policies.}
The policies are cold training, random reuse, four single-signal rules (generator proximity, gradient direction, task embedding, and source loss), and the learned score described above. Random chooses one fixed source per target and shares it across the three training seeds. The predictor, selections, data, seeds, optimizer, and analysis were fixed before the reported evaluation.

\paragraph{Training and accounting.}
All trajectories use output-only loss, AdamW \citep{loshchilov2019} at an untuned learning rate of $10^{-3}$, batch size four, fresh optimizer state, no scheduler, 200 optimizer steps, and validation every 25 steps. The fixed-update comparison gives every initialization the same 800 training sequences, under a quarter of one pass over the average training split. We record profiling, selection, optimization, evaluation, tokens, sequence lengths, and wall time separately. Conservative policy cost charges the full shared profile and selection process plus the selected arm's training, excludes evaluation, and treats library training as sunk. Runs used A100, H100, H200, and B200 GPUs; assignments varied across targets, so times are accounting diagnostics rather than controlled latency benchmarks.

\paragraph{Analysis.}
We average paired seeds within targets, then bootstrap the 12 target means with 10,000 resamples for the reported 95\% intervals \citep{efron1979}. Seeds are not treated as 36 independent tasks. Harm is the strict sign criterion in Section~\ref{sec:method}; it is not a significance test for each target. Learned-score-minus-comparator contrasts use paired target bootstraps and exact sign-flip tests with Holm correction across five contrasts \citep{holm1979}. Early and late summaries average steps 25--100 and 125--200; these windows were chosen after inspecting the trajectories and are descriptive. With 12 resampling units these are coarse estimates on a small, previously observed cohort.

\section{Results}

\subsection{Reuse reliably buys an early optimization head start}

\begin{figure}[t]
\centering
\includegraphics[width=\linewidth]{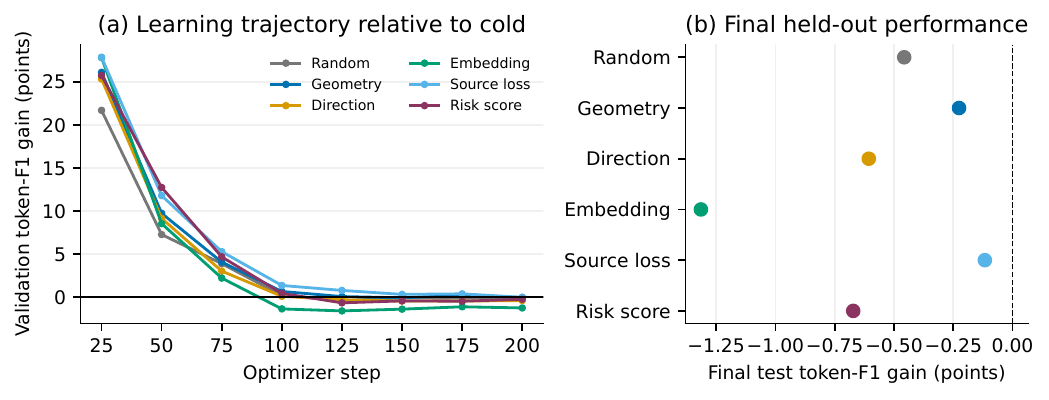}
\caption{Mean validation gain at each checkpoint (left) and final-test gain (right), relative to paired cold runs. The visual separation at step 25 largely disappears by step 125; final-test means are non-positive.}
\label{fig:curves}
\end{figure}

Table~\ref{tab:main} reports the evaluation outcomes. Mean curve utility is positive for every reuse policy, with target-bootstrap intervals above zero. Figure~\ref{fig:curves} shows that this average is dominated by the earliest measurement: step 25 supplies 58--88\% of each policy's summed gain. Excluding step 25 reduces policy means from 3.97--5.96 to 0.57--2.84 points; by step 125 all but source loss and geometry are negative. The utility is therefore checkpoint-grid dependent and describes early acceleration, not a lasting gain.

\begin{table}[t]
\centering
\caption{Post-hoc protocol-robustness evaluation on 12 previously observed targets with three paired seeds. Gains are token-F1 \emph{points} relative to cold; brackets are target-bootstrap 95\% intervals. Harm counts target-level curve utilities below zero, using unrounded values and a strict threshold.}
\label{tab:main}
\small
\input{data/main_table.tex}
\end{table}

The learned selector is 1.18 points above random and 0.13 above nearest-generator reuse, but 0.75 below source loss. Every paired interval includes losses and gains; exact sign-flip tests likewise resolve no contrast (raw $p\geq0.211$, Holm-adjusted $p=1.00$; Table~\ref{tab:paired}). These results establish neither superiority nor equivalence.

\begin{table}[t]
\centering
\caption{Post-hoc paired contrasts in validation-curve utility (F1 points). Parentheses contain Holm-adjusted exact sign-flip $p$ values.}
\label{tab:paired}
\small
\resizebox{\linewidth}{!}{\input{data/revision/contrast_table.tex}}
\end{table}

\subsection{Source choice changes tail risk more than mean utility}

\begin{figure}[t]
\centering
\includegraphics[width=.92\linewidth]{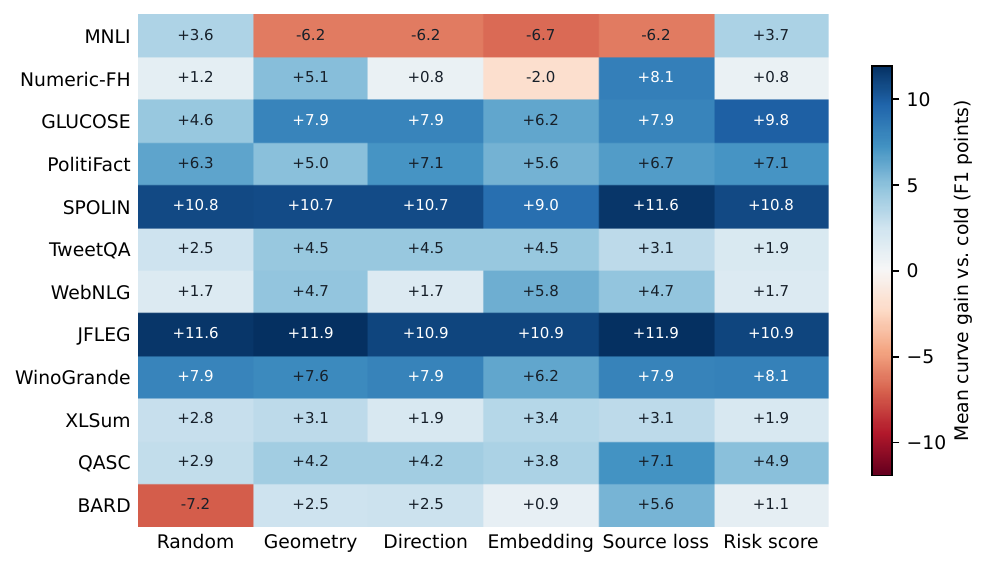}
\caption{Target-level validation-curve gains on 12 SNI target tasks \citep{wang2022}. Reuse helps unevenly across tasks, and policy averages conceal shared failures such as MNLI.}
\label{fig:targets}
\end{figure}

Average utility conceals target-level failures. The learned score has positive seed-mean utility on all 12 targets, whereas every comparator harms at least one (Table~\ref{tab:severity}, Figure~\ref{fig:targets}); the roughly six-point losses are large enough that a reasonable tolerance would not alter these counts. However, five of its 36 target--seed utilities are negative, its selections harmed three target means under the original protocol, and several constant sources also achieved zero harm there. Because the cohort had already been observed, this zero-harm result is post hoc and does not establish a safety advantage for the learned rule.

\begin{table}[t]
\centering
\caption{Post-hoc harm severity, in validation-curve F1 points. Shortfall averages the negative part over all 12 targets. The one-point threshold is illustrative, not a predeclared acceptance criterion.}
\label{tab:severity}
\small
\begin{tabular}{lrrr}
\toprule
Policy & Worst target gain & Mean shortfall & Loss $>1$ point\\
\midrule
Random & $-7.18$ & 0.599 & 1/12\\
Geometry & $-6.16$ & 0.513 & 1/12\\
Direction & $-6.16$ & 0.513 & 1/12\\
Embedding & $-6.74$ & 0.730 & 2/12\\
Source loss & $-6.16$ & 0.513 & 1/12\\
Learned score & $+0.80$ & 0.000 & 0/12\\
\bottomrule
\end{tabular}
\end{table}

The predictor accepts a source for every target, and removing its uncertainty penalty changes no selection. The cold option and penalty therefore provide no observed benefit. Nor is the score a calibrated lower confidence bound: in target-category cross-fitting it lies below observed utility for 60.7\% of edges and for all candidate edges on only 21.7\% of targets.

\subsection{Early gains do not translate to final quality}

Mean final-test differences are negative for all six policies, from $-1.31$ points for embedding selection to $-0.12$ for source loss (Table~\ref{tab:main}); intervals include zero except for embedding ($[-3.04,-0.15]$), and nine of 12 learned-score target means are negative. These shared signs are descriptive because policies reuse targets and sometimes sources, but no policy has evidence of a positive final-test gain. This held-out endpoint after 800 training sequences is distinct from utility averaged over eight earlier validation checkpoints: early acceleration does not imply improved final generalization or explain why the two outcomes differ \citep{ash2020}.

\subsection{Selector overhead exceeds the measured training window}

Observed mean acquisition time is 18.7 seconds for cold training and 21.2 for random reuse. Conservative fully charged means are 90.8 seconds for source loss, 94.9 for geometry, and 98.3 for the learned score: roughly 4.6 times random and 5.3 times cold. Profiling is shared, so these are pessimistic standalone charges; heterogeneous hardware also makes them accounting diagnostics rather than latency benchmarks.

The preregistered analysis intended to compare policies at matched wall time by interpolating each policy's utility to a common elapsed-time grid. That comparison is unavailable: for every target the full profiling charge exceeds the latest elapsed time reached by all policies, leaving no overlapping time interval to interpolate within. Zero targets have common wall-time coverage, and we report no time-matched effect rather than extrapolate beyond measured checkpoints. We note only what the measured window itself shows: the warm-start advantage is already exhausted by step 200, while an equal-time cold budget would extend several times further.

\section{Discussion}

\subsection{Interpreting the early reuse advantage}

The clearest practical result is that the relevant comparison is not only reuse versus cold training, but expensive selection versus cheap reuse. At the fixed update count, random reuse yields 4.04 points of validation-curve utility, or roughly 68\% of the best scored policy's 5.96-point gain. Its observed acquisition time is 21.2 seconds, whereas the conservative full-pipeline charge for source-loss selection is 90.8 seconds. These measurements do not establish a net efficiency benefit, but they do show that most of the observed trajectory gain does not require a sophisticated selector. Any selector must therefore justify its marginal profiling cost or demonstrate a reliable reduction in harmful transfer.

The trajectories limit that conclusion to early optimization. Reuse improves the first measured updates, yet cold training largely catches up and no reuse policy improves mean final-test quality. We do not identify the mechanism: copied parameters may supply only an initial lead, may later impose an unhelpful inductive bias, or both warm and cold trajectories may approach the same ceiling under the 800-sequence budget. The evidence therefore supports reuse as a warm start, not as a route to a better final model.

The geometry result reinforces the need to inspect policy decisions rather than only their average scores. Nearest-generator reuse selects the adapter trained on SNI task 196 (Sentiment140 answer generation) for all 12 targets, so its 5.08-point utility is numerically a constant-source baseline. It does not demonstrate that generator proximity contains target-conditioned information. A mismatch in scale between the one-step probe and trained generators may allow source norm to dominate the ranking, although the saved outcomes do not permit that mechanism to be tested directly. Geometry remains a plausible representation; this particular rule provides degenerate evidence for it.

Cheap reuse nevertheless carries tail risk. Random produces the worst target result ($-7.18$ points), and one draw per target cannot characterize its outcome distribution. Scored rules may reduce such failures, but the post-hoc zero-harm result for the learned rule is insufficient to quantify that protection. Evaluations should therefore report trajectory gains, final quality, and both the frequency and magnitude of target-level regressions, while charging selection cost against a cheap-reuse baseline.

\subsection{Design implications for continual agents}

Operationally, a continual agent needs three controls around adapter reuse. Its selector should optimize utility jointly with profiling cost, expose random and fixed-source baselines, and report whether its choices vary meaningfully across targets. The training controller should monitor progress during acquisition and permit identity initialization, abstention, or reset when a warm start becomes harmful. Finally, any acceptance threshold should be calibrated on tasks excluded from selector construction. These controls turn initializer reuse into an auditable decision that balances early learning progress, compute, and failure risk over time.

\subsection{Limits of the evidence}

The strongest limitation is that the reported evaluation reuses target identities whose earlier outcomes were already observed. It is a protocol-robustness test, not confirmation of generalization to previously unseen targets.

The training horizon is also narrow. Each trajectory contains 200 optimizer steps at batch size four, amounting to less than one quarter of a pass over the average target split. The disappearance of the warm-start advantage therefore applies to this acquisition budget and should not be read as a claim about converged training.

The library and cohort constrain external validity. All 23 adapters share one backbone and one OFT configuration, and the 12 heterogeneous SNI targets are not representative of the full benchmark. Selection within this homogeneous setting may be easier than reuse from a heterogeneous public library, where adaptive merging has shown limited benefits \citep{liu2026}. We also do not evaluate realized action as a standalone policy, geodesic selection, or geometric clustering.

Protocol and metric choices add further limits. Cross-task duplication has not been audited; overlap between source training data and target evaluation data could inflate warm-start scores relative to cold. Our nonstandard token-F1 metric retains only the first acceptable reference, which understates absolute scores on multi-reference tasks but applies equally to all policies.

Finally, random reuse is represented by only one source draw per target, so its expected performance and tail behavior remain uncertain. Task families and source relationships may also create dependence not captured by the target bootstrap. Because we do not retrain leave-one-feature-out predictors, the reported results cannot attribute value to individual selector features. The experiments isolate initializer selection rather than a full continual-learning system: library growth, inference-time routing, retention, and revisiting earlier tasks remain untested.

\subsection{Toward reliable continual adapter reuse}

The first priority is a new evaluation on fresh targets with a predeclared, cheaper profiling budget. In particular, reducing source-loss profiling from 64 examples to eight would test whether its ranking survives at a cost that could plausibly compete with random reuse. Development-side feature ablations could be performed alongside this experiment without selecting new policies from the reported evaluation outcomes.

The next priority is to broaden the evidence: repeat random source draws, audit cross-task overlap, and evaluate another backbone or adapter family such as LoRA. If abstention is intended to carry a risk interpretation, it will also require a separate calibration cohort and explicit assumptions about correlated choices and task shift \citep{geifman2017,angelopoulos2024}.

Ultimately, reuse should be tested inside a sequential agent that accumulates adapters, receives feedback, and revisits earlier tasks. A useful protocol would let an online controller choose among cold initialization, adapter reuse, and resetting a harmful warm start as the library grows. It should measure time to a target quality, cumulative acquisition performance, profiling-adjusted compute, target-level failures, routing accuracy, and retention. This would connect initializer selection with the distinct decisions of which adapter to use at inference and how to preserve earlier skills.

\section{Conclusion}

Adapter reuse is useful in this study primarily as a short-horizon optimization prior. Across the tested policies, copying an existing OFT adapter improves mean validation-curve F1 by roughly four to six points, with most of the gain concentrated at the earliest checkpoint. However, no policy shows evidence of improved mean final-test quality after the 200-step training budget. The learned selector has no resolved mean advantage over simpler rules, while fully charged profiling exceeds the measured training time and leaves no common wall-time coverage. These results motivate benchmarking selection against cheap reuse and paying for profiling only when it yields reproducible marginal gains or reduces harmful transfer on fresh tasks. Testing this value in a sequential agent will require cost-aware selection, monitored fallback, routing, and retention.

\begin{ack}
The experiments in this paper were run on the GPU cluster of the German Research Center for Artificial Intelligence (DFKI).
\end{ack}

\bibliographystyle{plainnat}
\bibliography{references}

\clearpage
\appendix
\section{Experimental Details}
\label{app:tasks}

\paragraph{Tasks and splits.}
Table~\ref{tab:tasks} lists the 12 evaluation tasks. Their identities match targets used in prior work \citep{ostapenko2024}, but our source library, backbone, adaptation procedure, prompting, and metric differ. The acquisition library contains 23 distinct development-task adapters.

\begin{table}[h]
\centering
\caption{The 12 SNI evaluation tasks \citep{wang2022}. Names identify the source datasets/task variants in the saved manifest; task IDs disambiguate them.}
\label{tab:tasks}
\small
\begin{tabular}{ll@{\hspace{1cm}}ll}
\toprule
SNI ID & Task & SNI ID & Task\\
\midrule
035 & WinoGrande & 202 & MNLI\\
039 & QASC & 242 & TweetQA\\
1153 & BARD & 304 & Numeric-FH\\
1356 & XLSum & 362 & SPOLIN\\
1557 & JFLEG & 613 & PolitiFact\\
1728 & WebNLG & 614 & GLUCOSE\\
\bottomrule
\end{tabular}
\end{table}

The saved manifests contain 67,992/22,665/11,333/11,334 development examples and 40,064/13,356/6,677/6,679 evaluation-cohort examples for training, profiling, validation, and test, respectively. Identical inputs are grouped before splitting, so the proportions can differ slightly from 60/20/10/10. Selection uses only a bounded subset of the profiling split; the accompanying data record provides exact task names, categories, instance indices, and source hashes.

\paragraph{Model and optimizer.}
The model identifier is \texttt{Qwen/Qwen3-1.7B}, not its separately released Base variant. We used Hugging Face model revision \texttt{70d244cc86ccca08cf5af4e1e306ecf908b1ad5e} to pin the exact model snapshot; PEFT is version 0.19.1. OFT uses non-shared blocks of size 16 on \texttt{q\_proj}, identity initialization, \texttt{use\_cayley\_neumann=False}, and no constrained-OFT projection. AdamW uses learning rate 0.001 and its other PyTorch defaults. The loader does not explicitly request a dtype or mixed precision. A warm trajectory starts from copied adapter parameters with fresh optimizer state. Source adapters and base weights are not trained during target acquisition.

\paragraph{Profiling.}
The direction probe reconstructs skew blocks from the negative raw gradient of packed parameters on a seeded shuffled mini-batch of four examples. The separate AdamW probe produces the generator used for the geometric query. Source loss is evaluated with each candidate mounted and genuinely varies across candidates; it is not a target-only constant. Source embeddings average frozen-base last-layer states from the first 32 source training examples, while target embeddings use target profiling examples. Within examples, padding is masked before averaging. Labels are included in the formatted text. Feature standard deviations have a floor of $10^{-8}$, ridge regularization is 1 with an unregularized intercept, and the penalty coefficient is 0.5.

\paragraph{Seeds and intervals.}
Input-group splitting uses a task-specific SHA256-derived seed from \texttt{20260825|task}. Random source selection uses a deterministic pseudorandom generator seeded by \texttt{20260825|target}; training seeds are 0, 1, and 2. The analysis uses 10,000 target bootstrap resamples with seed 20260831. Each interval resamples targets after averaging paired seed differences. The main text emphasizes effect sizes and paired bootstrap intervals rather than treating them as definitive tests.

\paragraph{Saved outcomes and regeneration.}
The accompanying script regenerates Table~\ref{tab:main}, Figures~\ref{fig:curves}--\ref{fig:targets}, and the early/late summaries from the saved target outcomes. The outcome package does not contain the adapter tensors needed to test whether source norm explains the geometry ranking. Full training reproduction additionally requires the model, SNI data, and the 23-source adapter library; repository documentation records the campaign files and software environment.

\section{Additional Acquisition Results}
\label{app:additional}

\paragraph{Earlier protocol and corrected evaluation.}
The earlier protocol used 12 targets and 24 initializations per target (cold plus 23 sources), giving 288 source-sweep cells; 24 selected-policy aliases produce the archived 312-cell accounting. That run had sequence-length and reference-dependent decoding discrepancies, so we repeated the evaluation with those issues corrected. The reported evaluation retains the source library, predictor, tasks, splits, and seeds but runs only unique policy-selected initializations, and therefore provides no new sweep over every source. Infrastructure failures were retried with identical configurations; retry artifacts are preserved outside the analyzed results.

Table~\ref{tab:selections} records the sources chosen by each policy. Geometry selects source 196 for every target, whereas the other rules choose between five and ten distinct sources. This decision pattern is why the main text interprets geometry as a constant-source baseline rather than evidence of target-conditioned selection.

\begin{table}[h]
\centering
\caption{Selected source task IDs in the reported evaluation.}
\label{tab:selections}
\scriptsize
\resizebox{\linewidth}{!}{\input{data/revision/selection_table.tex}}
\end{table}

The earlier protocol included a complete $12\times23$ source sweep. Uniformly averaging over its sources gives 2.90 F1 points, the per-target oracle gives 5.90, and the best post-hoc fixed source gives 5.12 with 0/12 harmed targets. These exploratory values neither enlarge the set of 12 independent targets nor validate a new selector: any policy chosen from that sweep would require evaluation on a fresh cohort.

\end{document}

%% file: data/main_table.tex
\begin{tabular}{lccc}
\toprule
Policy & Validation-curve gain & Harm & Final-test gain\\
\midrule
Cold & 0 (reference) & 0/12 & 0 (reference)\\
Random & 4.04 [1.29, 6.71] & 1/12 & -0.46 \\
Geometry & 5.08 [2.46, 7.49] & 1/12 & -0.23 \\
Direction & 4.49 [1.83, 7.12] & 1/12 & -0.61 \\
Embedding & 3.97 [1.27, 6.47] & 2/12 & -1.31 \\
Source loss & 5.96 [3.22, 8.35] & 1/12 & -0.12 \\
Learned score & 5.22 [3.13, 7.47] & 0/12 & -0.67 \\
\bottomrule
\end{tabular}

%% file: data/revision/contrast_table.tex
\begin{tabular}{lrrr}
\toprule
Contrast & Mean difference & Paired 95\% interval & Sign-flip $p$ (Holm)\\
\midrule
Learned score $-$ random & $+1.18$ & $[-0.13,\;2.87]$ & 0.211 (1.00)\\
Learned score $-$ geometry & $+0.13$ & $[-1.60,\;2.31]$ & 0.928 (1.00)\\
Learned score $-$ direction & $+0.72$ & $[-0.60,\;2.66]$ & 0.594 (1.00)\\
Learned score $-$ embedding & $+1.24$ & $[-0.59,\;3.37]$ & 0.287 (1.00)\\
Learned score $-$ source loss & $-0.75$ & $[-2.76,\;1.70]$ & 0.554 (1.00)\\
\bottomrule
\end{tabular}

%% file: data/revision/selection_table.tex
\begin{tabular}{lllllll}
\toprule
Target & Random & Geometry & Direction & Embedding & Source loss & Learned score\\
\midrule
202 & 1167 & 196 & 196 & 1168 & 196 & 099\\
304 & 096 & 196 & 1722 & 1725 & 1167 & 1722\\
614 & 1721 & 196 & 196 & 1292 & 196 & 1167\\
613 & 363 & 196 & 1338 & 1724 & 1167 & 1338\\
362 & 099 & 196 & 196 & 1725 & 155 & 099\\
242 & 091 & 196 & 196 & 196 & 1720 & 1721\\
1728 & 195 & 196 & 195 & 1167 & 196 & 195\\
1557 & 1721 & 196 & 1722 & 1722 & 091 & 1722\\
035 & 583 & 196 & 363 & 1168 & 363 & 1167\\
1356 & 1724 & 196 & 1338 & 284 & 196 & 1338\\
039 & 583 & 196 & 196 & 584 & 155 & 1167\\
1153 & 096 & 196 & 1338 & 195 & 363 & 1168\\
\midrule
Distinct sources & 9 & 1 & 5 & 10 & 6 & 7\\
\bottomrule
\end{tabular}